\documentclass[a4paper, oneside, twocolumn, notitlepage, 10pt]{extarticle_ecoc}
\usepackage{ecoc}
\usepackage{algpseudocode}
\usepackage{fancyvrb}
\usepackage{xcolor}
\definecolor{vbheadc}{HTML}{1F5FA8}
\definecolor{vbelidec}{HTML}{8A8A8A}
\definecolor{vbcommentc}{HTML}{3C7A55}
\definecolor{vbrule}{HTML}{9AA4B0}
\newcommand{\vbhead}[1]{\textcolor{vbheadc}{#1}}
\newcommand{\vbelide}[1]{\textcolor{vbelidec}{#1}}
\newcommand{\vbcomment}[1]{\textcolor{vbcommentc}{#1}}
\newcommand{\mainllm}{Fable~5.2}
\usepackage{subcaption}
\begin{document}
\selectlanguage{english}    %

\title{PolicyPolish: LLM-Guided Weight Editing of Reinforcement Learning Policies for Dynamic RMSA in Elastic Optical Networks}%

\author{
    Masayuki Shimoda\textsuperscript{(1)}
}

\maketitle                  %

\begin{strip}
    \begin{author_descr}

        \textsuperscript{(1)} Institute of Science Tokyo,
        \textcolor{blue}{\uline{shimoda@ict.eng.isct.ac.jp}}

    \end{author_descr}
\end{strip}

\renewcommand\footnotemark{}
\renewcommand\footnoterule{}

\begin{strip}
    \begin{ecoc_abstract}
        We propose PolicyPolish, in which an LLM improves a trained reinforcement-learning RMSA policy by editing its weights, guided by a few simulation runs. On NSFNET and JPN48, it reduces the blocking probability of Graph Transformer policies by up to 43\% without retraining.
    \end{ecoc_abstract}
\end{strip}

\section{Introduction}
Dynamic routing, modulation and spectrum assignment~(RMSA) using reinforcement learning~(RL)~\cite{sutton2018reinforcement,mnih2015human} has been studied extensively~\cite{8738827,shimoda_maskrsa_2021,Tanaka23}, and the Graph Transformer~(GT) trained with stabilized proximal policy optimization~(PPO)~\cite{schulman2017proximal} has been reported~\cite{doherty2026graph} to outperform the best heuristics~\cite{doherty2025reinforcement}.

Obtaining such a policy, however, requires costly tuning.
RL performance depends strongly on hyperparameters~\cite{henderson2018deep,andrychowicz2021matters}, and each training trial takes $10^8$ environment steps.
The GT was reported to outperform heuristics on JPN48 only after a second stage with a lower learning rate and entropy coefficient~\cite{doherty2026graph}.

We propose PolicyPolish, in which an LLM improves a trained policy for RMSA by editing its weights directly.
As in weight-space programming~\cite{takehi_wsp_2026}, the LLM finds the flaws of the policy and repairs them with targeted edits.
Because the edits are derived from an analysis of the policy rather than from gradients estimated over many episodes, PolicyPolish improves the policy with a few simulation runs instead of retraining.

Weight-space programming is a concept rather than a method and has improved trained networks by removing failures that dominated their behavior~\cite{takehi_wsp_2026}.
RL policies for RMSA do not fail in this way, as they already accept most requests, so their flaws are harder to find.
PolicyPolish turns weight-space programming into a method that improves such policies, with a prompt that describes the RMSA problem and simulation runs that return the blocking statistics and the decisions of the policy.

We apply PolicyPolish to GT policies trained with six hyperparameter settings on NSFNET and JPN48.
With 25 simulation runs, it reduces the service blocking probability of all 12 policies by up to 43\% on both NSFNET and JPN48.

\begin{algorithm}[t]
\caption{PolicyPolish}
\label{alg:polish}
\begin{algorithmic}[1]
\footnotesize
\Require weights $\theta_0$ of the trained policy, pass budget $B$, prompt $p$
\State $\theta \gets \theta_0$, $b \gets 0$, $x \gets p$
\Loop
  \State $a \gets \mathrm{LLM}(x, b)$ \Comment{one action, given the history}
  \If{$a$ is finish and $b = B$}
    \State \Return $\theta$
  \ElsIf{$a$ is code execution}
    \State run the code, which may overwrite $\theta$
    \State $x \gets$ output of the code
  \ElsIf{$a$ is evaluation or inspection and $b < B$}
    \State $x \gets$ result of running $\theta$ in the simulator
    \State $b \gets b+1$
  \Else \Comment{pass beyond $B$ or finish before $B$}
    \State $x \gets$ notice that $a$ is not executed
  \EndIf
\EndLoop
\end{algorithmic}
\end{algorithm}

\section{PolicyPolish}
PolicyPolish improves a trained RL policy by letting an LLM edit its weights in an iterative loop~(Algorithm~\ref{alg:polish}).
It takes the weights $\theta_0$ of the trained policy, a budget $B$ on \emph{passes}, i.e., runs of the policy for evaluation or inspection, and a prompt~$p$, and returns the edited weights~$\theta$ after the LLM finishes having used up~$B$.

Like an LLM agent~\cite{yao2023react}, the LLM chooses one of four actions in each turn:
(1)~\emph{code execution}: runs the LLM's code that analyzes the weights and may write edited ones;
(2)~\emph{policy evaluation}: returns the service blocking probability~(SBP) of the edited policy together with blocking statistics;
(3)~\emph{policy inspection}: returns the inputs and internal activations of the original and edited policies at sampled network states; and
(4)~\emph{finish}: ends the editing and is accepted only after the budget is used up.
In its reply, the LLM writes Python code for code execution and JSON arguments, such as the number of requests to simulate, for policy evaluation and inspection.
The result of each of the first three actions is given to the LLM as the next input.

\textbf{Prompt Design:} The prompt, written in natural language, includes the task, the trained policy, the pass budget $B$, guidelines and rules, but no weight values~(Fig.~\ref{fig:prompt}).
The task is to reduce the SBP by editing the weights directly, and is given with the RMSA problem, the evaluation protocol and the SBPs of the original policy and KSP-FF as references.
The policy is given as its source code and the names and shapes of its weight tensors, whose values the LLM reads through code execution.
The budget $B$ is given with the formats of the two pass actions, and every result of an action reports the number of passes used, $b$.
The guidelines ask the LLM to diagnose before editing, confirm that an edit changes the behavior as predicted, compare edits on the same requests, and state a hypothesis per code block and keep notes.
The rules forbid any training and running the policy other than through passes, but allow simulating the network environment without the policy.

\begin{figure}[t]
\begin{Verbatim}[frame=single,framesep=1.5mm,fontsize=\scriptsize,rulecolor=\color{vbrule},commandchars=\\\{\}]
\vbhead{--- Task ---------------------------------------}
TASK. You are given the weights of a trained
reinforcement-learning policy for dynamic
routing, modulation and spectrum assignment
(RMSA) \vbelide{[...]}: a Graph Transformer (GT) trained
with PPO. Your job is to make it block fewer
connection requests by EDITING ITS WEIGHTS
DIRECTLY \vbelide{[...]}
THE PROBLEM. NSFNET (14 nodes, 22 bidirectional
links; each link has 80 frequency slots \vbelide{[...]}
HOW IT WILL BE MEASURED. \vbelide{[...]} the unedited
network blocks about 1.7% of requests and the
heuristic KSP-FF \vbelide{[...]} about 2.3%.
\vbhead{--- Trained policy -----------------------------}
THE NETWORK. One token per link (22 tokens).
\vbelide{[...]} embedding 128, 4 heads, 2 layers \vbelide{[...]}
Tensors (602,885 numbers): \vbelide{[...]}
# xlron/models/transformer.py
\vbelide{[full source code]}
\vbhead{--- Pass budget --------------------------------}
2. Two pass tools with a budget of 25 passes in
total; each use of either tool counts as one
pass \vbelide{[...]}
 (a) EVAL: \vbelide{[...]} \{"model": "edited" | "original"
 | "both", "requests": up to 1000000\} \vbelide{[...]}
 (b) PROBE: \vbelide{[...]} \{"driver": "edited" |
 "original", "n_states": up to 256, \vbelide{[...]}\}
\vbhead{--- Guidelines ---------------------------------}
HOW TO WORK.
1. Diagnose first: find out where the network's
choices are bad, using eval records and probes.
\vbelide{[...]}
\vbhead{--- Rules --------------------------------------}
RULES. Not allowed: (a) gradient descent or any
other training \vbelide{[...]}; (b) running the network
other than through the pass tools \vbelide{[...]}
\end{Verbatim}
\vspace{-0.8em}
\caption{Prompt $p$ given to the LLM at the start of editing~(abridged; dashed header lines added).}
\label{fig:prompt}
\end{figure}

\textbf{PolicyPolish in Action:} Figure~\ref{fig:flow} shows actual actions written by the LLM when polishing the GT policy on NSFNET.
The LLM first examines the weights and evaluates the original policy.
After inspecting the policy, the LLM finds that the policy often places requests of at most two frequency slots in the highest of the four spectrum blocks, where KSP-FF uses the lowest, and records this diagnosis in its own notes.
It also writes its own simulator of the RMSA rules, with which it compares heuristics without using passes.
It then edits the output-layer bias so that the policy prefers lower blocks and evaluates the edited policy.

\begin{figure}[t]
\begin{Verbatim}[frame=single,framesep=1.5mm,fontsize=\scriptsize,rulecolor=\color{vbrule},commandchars=\\\{\}]
\vbhead{--- Turn 1: code execution (Python) ------------}
\vbcomment{# Hypothesis: first get an overview of the weights}
for n in NAMES:
    a = load_original(n)
    print(f"\{n:60s\} \{str(a.shape):18s\} "
          f"mean=\{a.mean():+.4f\} std=\{a.std():.4f\}")
\vbhead{--- Turn 2: policy evaluation (JSON) -----------}
\{"model": "original", "requests": 1000000\}
\vbhead{--- Turn 5: policy inspection (JSON) -----------}
\{"driver": "original", "n_states": 256,
 "warmup": 3000, "stride": 37, "seed": 1\}
\vbhead{--- Turn 32: code execution (Python) -----------}
\vbcomment{# Hypothesis: a final-layer bias edit}
\vbcomment{# delta=-0.2*[0,1,2,3] prefers lower blocks}
b = load_original('actor_mlp.layers.1.bias')
b2 = b + np.array([0,-1,-2,-3])*0.2
save_edit('actor_mlp.layers.1.bias', b2)
notes = """# notes
## Diagnosis
- logit(p,b) = sum_\{l in p\} c(l,b) holds exactly
- vs KSP-FF in 503 states: 172 choose another
  block on the same path (n<=2: block 0 -> 3)
- simulator /work/sim.py matches all 102,400
  action masks \vbelide{[...]}"""
\vbhead{--- Turn 33: policy evaluation (JSON) ----------}
\{"model": "edited", "requests": 1000000\}
\end{Verbatim}
\vspace{-0.8em}
\caption{Actions written by the LLM~(abridged; dashed turn headers added; the LLM's Japanese comments translated).}
\label{fig:flow}
\end{figure}

\section{Experimental Settings}

We evaluate PolicyPolish on dynamic RMSA in two networks of different sizes, NSFNET~(14 nodes, 22 links) and JPN48~(48 nodes, 82 links).
Both follow the settings in the code of Ref.~\cite{doherty2026graph}: 80 frequency slots~(FSs) per link, $K=50$ paths, 25--50\,Gbps requests, 145 and 260\,Erlang, respectively, and the highest-order modulation format whose reach covers the path length, among 16QAM~(625\,km), 8QAM~(1250\,km), QPSK~(2500\,km) and BPSK.
As heuristic baselines, we use KSP-FF and FF-KSP~\cite{doherty2025reinforcement}, both with $K=50$ paths sorted by hop count.

We apply PolicyPolish to GT policies trained for $10^8$ steps with the architecture and stabilized PPO~\cite{schulman2017proximal} of Ref.~\cite{doherty2026graph}.
The GT chooses one of the $K$ paths and one of four blocks of 20 FSs, and allocates the request at the lowest available FS in that block, as in Ref.~\cite{doherty2026graph}.
We keep the checkpoint with the lowest SBP on the training episodes.

PolicyPolish uses $B=25$ passes, and each evaluation simulates up to $10^6$ requests, as chosen by the LLM.
Code execution is limited to 150 runs of up to 900\,s on a CPU without a GPU.
We measure the SBP of all policies on $10^6$ requests with greedy actions and a seed not used during PolicyPolish.
All simulations and training run in XLRON~\cite{10526884} on an NVIDIA RTX A6000 GPU.

\section{Improvement Across Training Settings}
We first examine whether PolicyPolish improves GT policies regardless of the hyperparameters used to train them.
To this end, we train the GT under six hyperparameter settings that combine entropy coefficients $\{0.005, 0.0175, 0.05\}$ with learning rates $\{10^{-3}, 5\times10^{-3}\}$.
P1--P3 use $10^{-3}$ and P4--P6 use $5\times10^{-3}$, each in increasing order of the entropy coefficient, and P5 uses the hyperparameters of Ref.~\cite{doherty2026graph}.
We apply PolicyPolish three times to each policy with Claude~\mainllm~\cite{anthropic2026fable52}.

\begin{figure}[t]
\centering
\begin{subfigure}[b]{0.49\columnwidth}
\centering
\includegraphics[width=\linewidth]{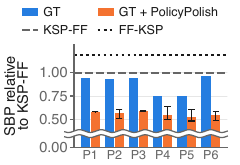}
\caption{NSFNET, 145\,Erlang}
\label{fig:main_nsf}
\end{subfigure}\hfill
\begin{subfigure}[b]{0.49\columnwidth}
\centering
\includegraphics[width=\linewidth]{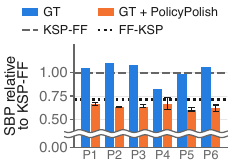}
\caption{JPN48, 260\,Erlang}
\label{fig:main_jpn}
\end{subfigure}
\caption{SBP relative to KSP-FF of the GT policies P1--P6 before and after PolicyPolish with \mainllm. Bars show the mean of three runs and error bars the range.}
\label{fig:main}
\end{figure}

On average over the three runs, PolicyPolish reduces the SBP of all six GT policies in both networks by 27--43\% on NSFNET and 20--43\% on JPN48, to below the SBPs of KSP-FF and the best GT policy of the grid~(Fig.~\ref{fig:main}).
On JPN48, FF-KSP outperforms KSP-FF with an SBP of 3.09\%, and PolicyPolish brings all six policies below FF-KSP on average, by up to 15\%, although one of the three runs on P4 stays above it.
No GT policy reaches FF-KSP, even after a second training stage of P5 as in Ref.~\cite{doherty2026graph}, in which the best of the 19 checkpoints reaches 3.47\%; we use the lowest entropy coefficient and learning rate of our grid, as neither Ref.~\cite{doherty2026graph} nor its code gives them.

\section{Generalization to Other Loads}
\begin{figure}[t]
\centering
\begin{subfigure}[b]{0.49\columnwidth}
\centering
\includegraphics[width=\linewidth]{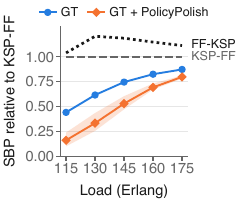}
\caption{NSFNET}
\label{fig:load_nsf}
\end{subfigure}\hfill
\begin{subfigure}[b]{0.49\columnwidth}
\centering
\includegraphics[width=\linewidth]{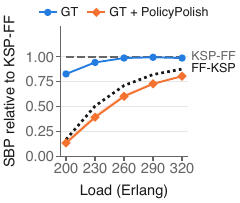}
\caption{JPN48}
\label{fig:load_jpn}
\end{subfigure}
\caption{SBP relative to KSP-FF versus load for P5. Training and PolicyPolish~(\mainllm) use only 145 and 260\,Erlang, and the band shows the range of three runs.}
\label{fig:load}
\end{figure}

For P5, the improvement carries over from the 145 and 260\,Erlang used for training and PolicyPolish to other loads~(Fig.~\ref{fig:load}): all three runs achieve a lower SBP than the GT, KSP-FF and FF-KSP at all loads in both networks.
The reduction from the GT decreases with the load, from 63\% to 9\% on NSFNET and from 84\% to 18\% on JPN48.

\begin{figure}[t]
\centering
\begin{subfigure}[b]{0.49\columnwidth}
\centering
\includegraphics[width=\linewidth]{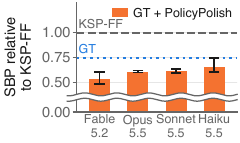}
\caption{SBP}
\label{fig:ablation_sbp}
\end{subfigure}\hfill
\begin{subfigure}[b]{0.49\columnwidth}
\centering
\includegraphics[width=\linewidth]{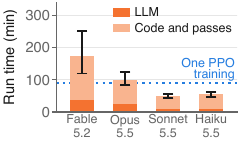}
\caption{Run time}
\label{fig:ablation_time}
\end{subfigure}
\caption{SBP relative to KSP-FF and run time of PolicyPolish with each LLM on P5 for NSFNET. Bars show the mean of three runs and error bars the range. Stalled LLM calls and passes delayed by the GPU shared with training are replaced by the median duration in the same run.}
\label{fig:ablation}
\end{figure}

\begin{figure}[t]
\centering
\begin{subfigure}[b]{\columnwidth}
\centering
\includegraphics[width=\linewidth]{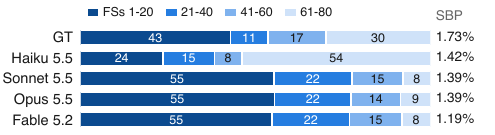}
\caption{Share~(\%) of the accepted requests by the first FS}
\label{fig:behavior_fs}
\end{subfigure}
\begin{subfigure}[b]{\columnwidth}
\centering
\includegraphics[width=\linewidth]{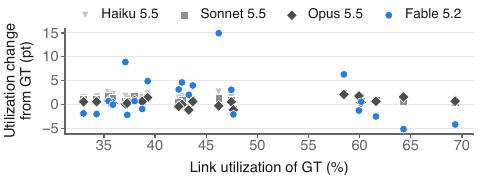}
\caption{Change in the utilization of each link against its utilization for the GT; each dot is a link}
\label{fig:behavior_links}
\end{subfigure}
\caption{Behavior of P5 on NSFNET before and after PolicyPolish. For each LLM, the run with the median SBP of the three runs is shown.}
\label{fig:behavior}
\end{figure}

\section{Effect of the LLM}
We study how the result of PolicyPolish depends on the LLM, using P5 for NSFNET and $B=25$ passes in all runs.
We run PolicyPolish three times with each of Claude Fable~5.2~\cite{anthropic2026fable52}, Opus~5.5~\cite{anthropic_opus55}, Sonnet~5.5~\cite{anthropic_sonnet55} and Haiku~5.5~\cite{anthropic_haiku55}, and compare the SBP and the run time, i.e., the wall-clock time of one run of PolicyPolish.

Fable~5.2 achieves the lowest SBP and Haiku~5.5 the highest, whereas the run time depends mainly on how much analysis code the LLM runs~(Fig.~\ref{fig:ablation}).
Fable~5.2 reduces the SBP from 1.73\% to 1.23\% on average and to 1.10\% in its best run, whereas Opus~5.5 and Sonnet~5.5 reach 1.40\% and 1.41\%, respectively, and Haiku~5.5 reaches 1.52\% and leaves P5 unchanged in one of its three runs.
Sonnet~5.5 reaches nearly the same SBP as Opus~5.5 in 48\,min instead of 100\,min, and Fable~5.2 takes 175\,min, of which the LLM accounts for only 38\,min, because it runs more and heavier analysis code.
One run of PolicyPolish takes 0.5--2 times as long as one PPO training run of 90\,min on average, but polishing any policy of our grid gives a lower SBP than the best of the six policies, whose training takes about 9\,h in total.

\section{Changes in Policy Behavior}
PolicyPolish mainly changes where the GT places the requests in the spectrum~(Fig.~\ref{fig:behavior_fs}).
The GT allocates 43\% of the accepted requests starting from the lowest 20 FSs and 30\% starting from the highest 20 FSs, which agrees with the diagnosis of the LLM that the GT often places requests of at most two FSs in the highest block~(Fig.~\ref{fig:flow}).
With Sonnet~5.5, Opus~5.5 and Fable~5.2, PolicyPolish packs the requests toward the lowest FSs and reduces the share of the highest 20 FSs to 8--9\%, whereas with Haiku~5.5 it packs them toward the highest FSs.
With Fable~5.2, PolicyPolish achieves the lowest SBP despite a similar distribution, as the resulting GT also avoids the busiest links and lowers the maximum link utilization from 69\% to 65\%~(Fig.~\ref{fig:behavior_links}).

\section{Conclusion}
We proposed PolicyPolish, in which an LLM improves a trained RL policy for dynamic RMSA by directly editing its weights.
It reduced the SBP of all GT policies by up to 43\% on both NSFNET and JPN48 with 25 passes and no retraining, on average to below those of KSP-FF and FF-KSP.

\clearpage

\printbibliography
\vspace{-4mm}

\end{document}